\documentclass[letterpaper, 10 pt, conference]{ieeeconf}
\usepackage[ruled,vlined]{algorithm2e}
\usepackage{amssymb}
\usepackage{hyperref}
\usepackage{amsmath,amssymb,amsfonts}
\usepackage{graphicx}
\usepackage{booktabs}
\usepackage{multirow}
\usepackage{subcaption}
\usepackage{cite}
\usepackage{multicol}
\usepackage{flushend}

\IEEEoverridecommandlockouts

\title{\LARGE \bf
Latent-Space Action Optimization under Implicit Constraints for Robotic Manipulation
}

\author{Yi Wang$^{1}$, Ko Ayusawa$^{2}$, Gentiane Venture$^{1}$, and Eiichi Yoshida$^{3}$
\thanks{$^{1}$Yi Wang and Gentiane Venture are with the Graduate School of Engineering, The University of Tokyo, Japan. {\tt\small \{yiw1022, venture\}@g.ecc.u-tokyo.ac.jp}}
\thanks{$^{2}$Ko Ayusawa is with the Research Institute on Human and Societal Augmentation, National Institute of Advanced Industrial Science and Technology (AIST), Kashiwa, Chiba, Japan. {\tt\small k.ayusawa@aist.go.jp}}
\thanks{$^{3}$Eiichi Yoshida is with the Department of Medical and Robotic Engineering Design, Tokyo University of Science, Japan. {\tt\small eiichi.yoshida@rs.tus.ac.jp}}%
}

\begin{document}

\maketitle
\thispagestyle{empty}
\pagestyle{empty}

\begin{abstract}

Robot manipulation tasks can often be formulated as a constrained optimization problem, where the feasibility constraints are imposed by dynamics, object contacts, and kinematic requirements. However, effectively formulating these implicit and hybrid constraints for the real-world tasks presents significant challenges. In this work, we propose a data-driven reparameterization approach that enables optimization motion planning without explicit constraint specification. Given a feasible demonstration set, we train a Transformer-based Conditional Variational Autoencoder (CVAE) model, where the decoder acts as a differentiable generator that maps latent vectors to feasible action consistent with the current visual observation. Planning is formulated as an optimization over the latent variable with respect to an additional task objective specified by the user, and can be solved using standard gradient-based optimizers. To maintain consistency with the learned statistical representation during optimization and thereby effectively restrict the search to the data-driven action constraints, we introduce a prior-aware penalty term in optimization inference. Experiments on the real-world and contact-rich block assembly task demonstrate that the learned decoder preserves constraints' feasibility at high rates of about $\geq 97\%$ across all phases. In the online optimization inference, latent space optimization improves motion quality by extra objective function setting, such as reducing insertion-phase jerk by $14.61 \%$ and acceleration by $10.84 \%$ compared to unoptimized latent sampling. More result and experiment can be found at \url{https://yiwangyw.github.io/latent-space-action-optimization/}.

\end{abstract}

\section{INTRODUCTION}

\begin{figure}
    \centering
    \includegraphics[width=\linewidth]{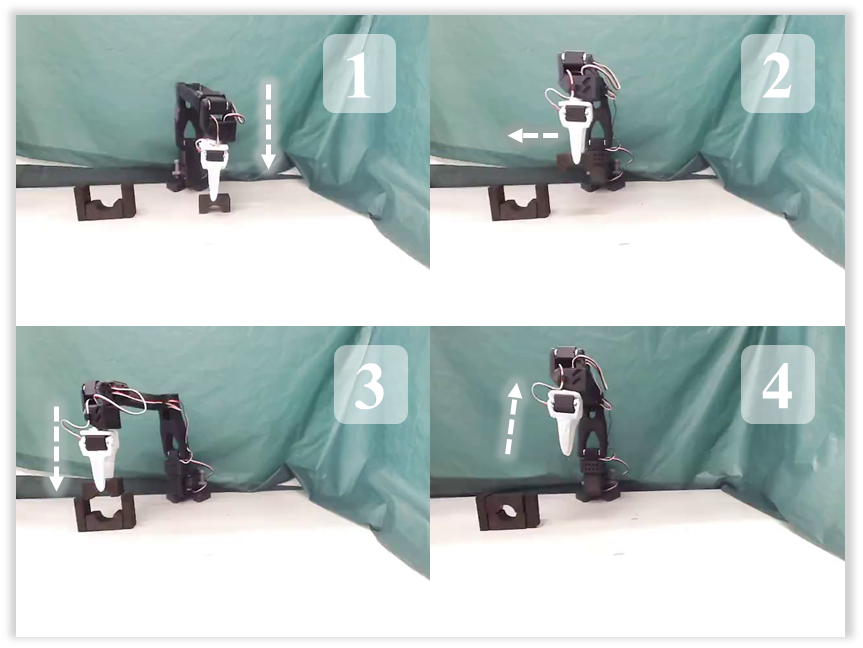}
    \caption{Block-Building Manipulation: (1) the gripper approaches and grasps a wooden block; (2) the robot transports the block toward the partially built structure; (3) the robot inserts the block; (4) the robot opens the gripper and returns without touching the blocks. Dashed arrows indicate the intended motion direction.}
    \label{fig:Block-Building Manipulation_example}
\end{figure}

Unlike free-space motion planning, robotic manipulation involves intricate interactions with objects in the environment, which can often be expressed as constraints optimization problem \cite{sleimancontact}. Consider a block-building task, as
illustrated in Fig. \ref{fig:Block-Building Manipulation_example}.The robot must safely move, align, and place the block at the specified angle and force with minimal disturbance to the existing structure. However, reliably specifying such constraints across a wide range of real-world tasks remains highly challenging. A common and intuitive approach is to explicitly encode kinematic, dynamic, and contact-related constraints using the robot-object relative pose\cite{zhang2023simultaneous,lee2023uncertain} and object 3D point model; yet, accurately modeling physical interactions is labor-intensive and often brittle under uncertainty and environmental variation. Moreover, beyond physical feasibility, manipulation in human environments are adapted to human preferences, which is difficult to encode mathematically. Data-driven methods alleviate this modeling burden by learning preferences and interaction patterns from demonstrations. For example, end-to-end visuomotor policies map observations directly to actions \cite{brohan2022rt1,zitkovich2023rt2}, implicitly capturing rich interaction patterns. Nevertheless, these policies are limited interpretability and difficult to adapt to new constraints or preferences without extensive fine-tuning. Recent hybrid methods combine learning with optimization-based planning \cite{9197291,sutanto2021learning,hansen2024tdmpc2}. Yet, learned perception-conditioned constraints often make trajectory optimization nonconvex, computationally demanding, and sensitive to initialization. Therefore, we ask whether there exists a constraint representation that can (i) capture such implicit constraints and adapt to visual feedback (ii)integrates naturally with constrained-optimization frameworks and diverse cost functions, and (iii) be solved efficiently using standard gradient-based methods and modern numerical solvers?

In this work, we formulate constrained manipulation planning through learned reparameterization. We train a conditional VAE on task-specific feasible trajectories demonstrated by a human expert, replacing direct optimization over action sequences with optimization over latent variables. The decoder defines a differentiable map from the latent space to action trajectories, enabling planning and control in a compact and feasible space. By conditioning the model on visual observations and the current robot state, we capture scene-dependent variations in the feasible trajectory set. At deployment, we embed the model in the receding-horizon control to compensate for disturbances and model mismatch. We further regularize latent updates toward high-density regions of the learned latent distribution, helping decoded trajectories remain close to the demonstrated feasible space. In the experiments, we demonstrated the effectiveness of our approach, where needs to meet relatively strict pose and mechanical constraints.

Our contributions are summarized as follows:
\begin{enumerate}
    \item \textbf{Reparameterization-based constrained planning via learning.} We propose a data-driven reparameterization framework that replaces optimization in the raw action space with optimization in a learned latent space. A CVAE trained on feasible demonstrations serves as an implicit constraint model, where the decoder acts as a differentiable mapping that parameterizes the constraint-satisfying space.
    \item \textbf{Receding-horizon control with vision for robust execution.} We condition feasibility on visual observations and combine latent-space optimization with receding-horizon control, using once-per-window visual feature extraction and periodic replanning for robustness to environment disturbing and variety.
    \item \textbf{Latent distribution regularization for feasibility preservation.} We design a latent regularization term that penalizes deviation from typical regions of the learned latent distribution, encouraging optimization to remain within the demonstrated feasible space and improving reliability during test-time search.
\end{enumerate}

\section{BACKGROUND AND RELATED WORKS}
\subsection{Learning from Demonstrations for Manipulation}
Robotic manipulation tasks can be viewed as the problem of representing and generating behaviors that satisfy task objectives, physical feasibility, and interaction constraints imposed by the environment. Complex and changeable environments and tasks make action feature representation a central challenge.

Learning from demonstrations (LfD) provides a data-driven means of
capturing manipulation behaviors and interaction structure from expert
examples, reducing the need for complete manual specification
~\cite{10705419}.At deployment, learning-based manipulation methods
can be broadly distinguished by how actions are generated. End-to-end
policies directly map observations to actions
~\cite{zhao2023act,shafiullah2022bet,florence2021ibc,
chi2023diffusionpolicy,brohan2022rt1,zitkovich2023rt2},
whereas learning-augmented planning methods incorporate learned costs,
constraints, dynamics models, or trajectory priors into a planning or
control loop
~\cite{9197291,sutanto2021learning,ng2000irl,
abbeel2004apprenticeship,finn2016guided,zhou2025dmpc,
pan2024mbd,hansen2024tdmpc2,zhao2024vlmpc}.

These paradigms make different trade-offs. End-to-end policies can
capture complex manipulation behaviors, but they offer limited
flexibility for incorporating new task objectives at test time.
Learning-augmented planning provides greater control over such
objectives, yet the resulting optimization can remain high-dimensional
and nonconvex. This motivates a compact latent reparameterization learned from feasible demonstrations and conditioned on the current observation, enabling efficient optimization of new task objectives at deployment.

\subsection{Constrained Optimization for Robot Control}

Let $x_t \in \mathbb{R}^{n_x}$ denote the robot state at time step $t$ and $u_t \in \mathbb{R}^{n_u}$ denote the control input. Given a planning horizon $T$, a robot dynamic model is:

\begin{equation}
    x_{t+1} = f(x_t, u_t, t), \qquad x_0 \in \mathbb{R}^n
    \label{eq:dyneq}
\end{equation}

We have the predefined initial configuration and the constraints settings, aiming to plan an optimal trajectory and controls to reach a target:

\begin{equation}
    \begin{aligned}
        \min \quad &
\sum_{t=0}^{T-1} \ell(x_t, u_t) + \ell_T(x_T) \\
        \text{s.t.}\quad &
x_{t+1} = f(x_t, u_t), \qquad t=0,\ldots,T-1,\\
        & g_i(x_{0:T}, u_{0:T-1}) \le 0, \qquad i = 1,2,\ldots,l, \\
        & h_j(x_{0:T}, u_{0:T-1}) = 0, \qquad j = 1,2,\ldots,p.
    \end{aligned}
    \label{eq:ocp}
\end{equation}

 where $\ell(\cdot)$ and $\ell_T(\cdot)$ are stage and terminal costs, and $g_i(\cdot)$ and $h_j (\cdot)$ are inequality and equality constraint functions, respectively. During a manipulation task, constraints arise from combinatorial requirements of the robot’s actions in relation to the environment, which are often difficult to model explicitly and accurately.

\subsection{\texorpdfstring{$\beta$}{beta}-VAE for Trajectory Modeling}

We model robot behavior by learning a generative distribution over feasible trajectories using a $\beta$-VAE. Specifically, we introduce a low-dimensional latent variable $z$ and define a Gaussian latent-variable model with a standard normal prior

\begin{equation}
    p(z)=\mathcal{N}(0,I),
    \label{eq:prior}
\end{equation}

VAE is composed of an encoder and a decoder:

\begin{equation}
    q_{\phi}(z\mid x)=\mathcal{N}\!\big(z;\ \mu_{\phi}(x),\ \mathrm{diag}(\sigma^2_{\phi}(x))\big),
    \label{eq:e_latent}
\end{equation}

where $\mu_{\phi}(x)$ and $\sigma_{\phi}(x)$ are produced by Encoder with parameters $\phi$. The decoder models the conditional likelihood with a Gaussian distribution:

\begin{equation}
    p_{\theta}(x\mid z)=\mathcal{N}\!\big(x;\ \mu_{\theta}(z),\ \sigma_x^2 I\big)
\end{equation}

Learning proceeds by maximizing the evidence lower bound (ELBO), which decomposes into a reconstruction term and a KL regularization term. For $\beta$-VAE, we minimize

\begin{equation}
    \mathcal{L}_{\beta}(x)
    = \mathbb{E}_{q_{\phi}(z\mid x)}
      \bigl[-\log p_{\theta}(x\mid z)\bigr]
    + \beta\,\mathrm{KL}\!\bigl(
      q_{\phi}(z\mid x)\,\|\,p(z)
    \bigr).
    \label{eq:beta_vae}
\end{equation}

where the first term is a reconstruction loss and the second term regularizes the posterior to remain close to the prior. The coefficient $\beta$ controls the trade-off between reconstruction accuracy and latent regularization. In the context of trajectory modeling, it is important to choose a suitable $\beta$ to formulate the latent space to support stable gradient-based search over $z$, while still capturing the dominant modes of feasible behavior.

\begin{figure*}
    \centering
    \includegraphics[width=1\linewidth]{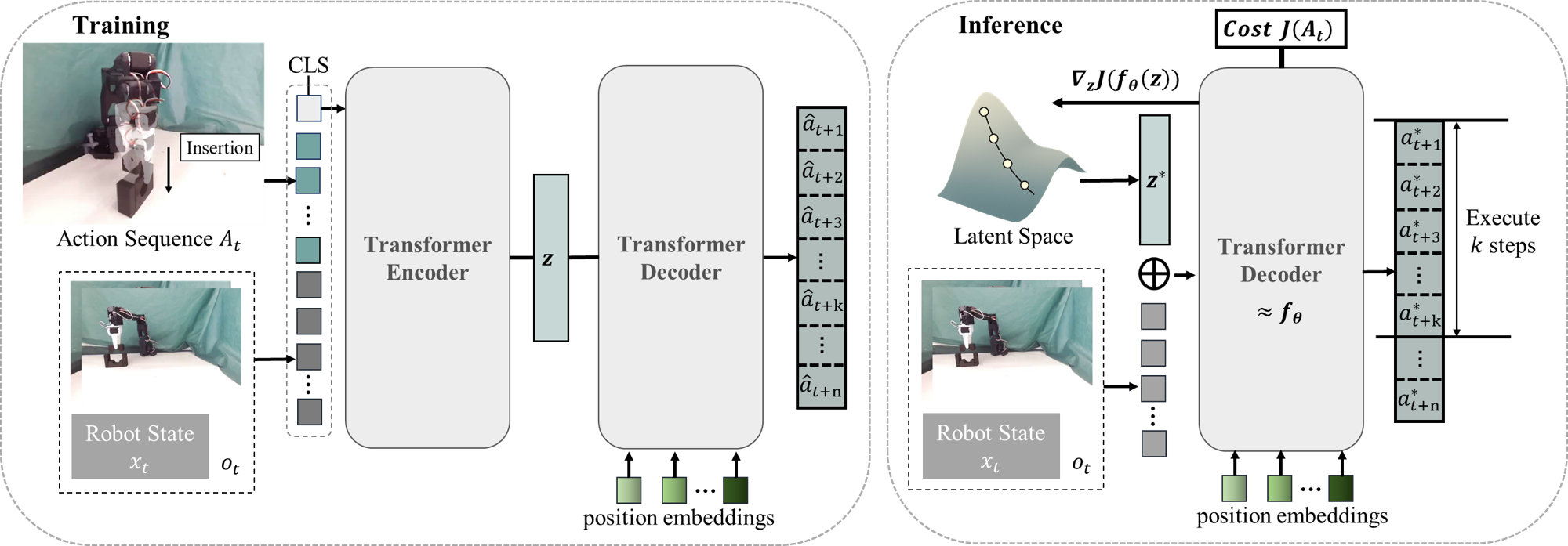}
    \caption{Overview of Our Method. Left: The CVAE contains an Encoder and Decoder. It is trained with observation as conditions and action sequences. Right: In the inference, the decoder is the differentiable mapping in the latent space optimization. We optimize $z*$ with a plug-and-play objective and gradient from the decoder. $z*$ will be combined with observation tokens and pass the decoder to get the planning action sequence. In the real world, we only execute $k$ steps.}
    \label{fig:framework}
\end{figure*}

\subsection{Problem Statement}
We consider manipulation planning over a finite horizon of length $T$. At time $t$, the robot receives an observation $o_t$ and plans control action sequence $\{a_{t+\ell}\}_{\ell=1}^{T}$ with $a_{t}\in\mathbb{R}^{d}$. We denote the corresponding action horizon by
\begin{equation}
    A_t \triangleq a_{t+1:t+T} \in \mathbb{R}^{T\times d}.
    \label{eq:horizon_def}
\end{equation}
In manipulation, constraints are various on both the scene and the interaction phase, so we formalize them using a time and context dependent feasible set
\begin{equation}
    \mathcal{F}_t(o_t)\ \triangleq\ \left\{A \in \mathbb{R}^{T\times d}\ \middle|\ g_{j,t}(A; o_t)\le 0,\ j=1,\dots,m_t \right\},
    \label{eq:feasible_set_time}
\end{equation}
where $g_{j,t}(\cdot)$ may encode kinematic limits, collision avoidance, and contact consistency, and can vary across time and context.

To capture the constraints structure of $g_{j,t}(\cdot)$, we first collect a set of feasible demonstrations
$\mathcal{D}_{\mathrm{demo}}=\{\tau^{(i)}\}_{i=1}^{N}$,
where each demonstration trajectory $\tau^{(i)}=\{(o^{(i)}_t, a^{(i)}_t)\}_{t=1}^{L_i}$ is recorded at a fixed control rate. Given a dataset of expert feasible demonstrations, our goal is to learn a differentiable reparameterization map
\begin{equation}
    f_{\theta}: \mathbb{R}^{k}\times \mathcal{O} \rightarrow \mathbb{R}^{T\times d},
    \qquad
    \hat A_t = f_{\theta}(z; o_t),
    \label{eq:decoder_mapping}
\end{equation}
such that decoded output sequences remain feasible under the corresponding constraints
\begin{equation}
    f_{\theta}(z; o_t) = \mathcal{F}_t(\hat A_t)\in \mathcal{F}_t(o_t).
    \label{eq:feasible_decoding}
\end{equation}
It enables planning by optimizing in the latent space with a task objective $J(\cdot)$
\begin{equation}
    z^{\star} = \arg\min_{z \in \mathbb{R}^{k}} \ J\!\left(f_{\theta}(z; o_t)\right),
    \qquad
    A_t^{\star} = f_{\theta}(z^{\star}; o_t),
    \label{eq:latent_optimization}
\end{equation}
where $J(\cdot)$ can include multiple objective terms about user's preference.

\section{METHOD}

Our method is designed to recover a latent representation of unknown constraints for the manipulation planning task. We train a Transformer-based CVAE on feasible demonstrations to model the distribution of feasible action horizons conditioned on visual observations and robot states (Fig.~\ref{fig:framework}). With the learned decoder as a reparameterization mapping, planning is performed by direct optimal control in latent space.

\subsection{Feasible Action Dataset Construction}
For each demonstration trajectory $\tau^{(i)}=\{(o^{(i)}_t, a^{(i)}_t)\}_{t=1}^{L_i}$ defined in Section ~II, we noted the observation that integrates synchronized multi-view visual feedback and the current robot proprioceptive configuration
\begin{equation}
    o_t \triangleq \Big(\{I^{(m)}_{t}\}_{m=1}^{M}, x_t\Big),
    \label{eq:obs_def}
\end{equation}
where $\{I^{(m)}_{t}\}_{m=1}^{M}$ are RGB images captured from different $M$ viewpoints and $x_t$ is the robot state.

For the manipulation task, we represent the robot state configuration as
\begin{equation}
    x_t = [\mathbf{q}_t, g_t] \in \mathbb{R}^{d},
    \label{eq:state_def}
\end{equation}
where $\mathbf{q}_t$ denotes the joint angles and $g_t$ denotes the gripper state. Many manipulation systems expose low-level controllers that track desired joint targets together with a gripper command. To align the learning target with this interface, we focus on robot state $x$ and let $a_t \triangleq x_t$.

To learn the mapping in Eq. \ref{eq:feasible_decoding}, each action sequence $A^{(i)}_t$ in $\mathcal{D}$ must be feasible for constraints with respect to its corresponding start observation $o_t$. Therefore, we construct training pairs $(o_t, A_t)$, where $o_t$ provides the scene and robot state and $A_t$ is a feasible future action sequence from that state. These pairs are used to fit a conditional model over feasible action horizons, which is subsequently used for planning and control.

\subsection{Reparameterization via Transformer-CVAE}

In constrained manipulation, a single observation can correspond to multiple feasible action horizons that satisfy the same kinematic and dynamic constraints. A deterministic policy may average over these modes, reducing action diversity and making subsequent optimization less effective. We therefore model feasible action generation with a conditional variational autoencoder (CVAE), where the latent variable $z \in \mathbb{R}^{k}$ represents high-level intent and demonstration-specific variation within the feasible action set.

During training, the encoder
$q_{\phi}\!\left(z \mid A_t, o_t\right)$ approximates the posterior over $z$ given a demonstrated action $A_t$ under the observation context $o_t$. The camera images $\{I^{(m)}_{t}\}_{m=1}^{M}$ in $o_t$
are encoded into visual tokens by a pretrained ResNet-18, while the
robot state $x_t$ is projected into a proprioceptive token. A latent sample $z$ drawn
from this posterior is then provided to the decoder, while the same
observation tokens serve as its condition. The decoder
$p_{\theta}\!\left(A_t \mid z, o_t\right)$ models a distribution over
action horizons. For a fixed observation $o_t$, different latent samples $z$ can therefore generate diverse trajectories consistent with the
feasibility patterns in the demonstrations.

Therefore, we can use the decoder mean as a deterministic reparameterization:
\begin{equation}
    \hat{A}_{t} = f_{\theta}(z; o_t),
    \label{eq:dec_mapping}
\end{equation}
where changes in $z$ induce differentiable changes in the decoded
action horizon $\hat{A}_t$ under $o_t$.

\begin{algorithm}[t]
\caption{Latent-space receding-horizon planning with warm-started gradient optimization}
\label{alg:latent_oc}
\KwIn{
decoder $f_\theta$ (fixed at inference);
task cost $C_{\mathrm{task}}$;
planning horizon $T$; execute length $K \le T$;
current observation $o_t$;
gradient steps $N$; step size $\alpha$;
prior weight $\lambda_z$; latent stats $(\bar{\mu},\bar{\sigma})$;
max replans $H$; optional threshold $\epsilon$.
}
\KwOut{executed actions $\mathcal{A}$}

$\mathcal{A}\leftarrow [\ ]$;\;
$z_{\mathrm{prev}} \leftarrow \varnothing$;\;

\For{$h \leftarrow 1$ \KwTo $H$}{

    \tcp{Initialize latent}
    \eIf{$z_{\mathrm{prev}} \neq \varnothing$}{
        $z \leftarrow \textsc{StopGrad}(z_{\mathrm{prev}})$\;
    }{
        $z \leftarrow \mathbf{0}_{k}$ \tcp*{or sample $z \sim \mathcal{N}(0,I)$}
    }

    \tcp{Gradient-based latent optimization}
    \For{$i \leftarrow 1$ \KwTo $N$}{
        $\hat{A}_t \leftarrow f_\theta(z; o_t)$\;
        $J \leftarrow C_{\mathrm{task}}(\hat{A}_t, o_t) + \lambda_z\,D_M(z;\bar{\mu},\bar{\sigma})$\;
        $z \leftarrow \textsc{OptimizerStep}(z, \nabla_z J;\alpha)$\;
        \If{$J \le \epsilon$}{\textbf{break}}
    }

    \tcp{Execute first $K$ actions and re-observe}
    $A_t^{\star} \leftarrow f_\theta(z; o_t)$\;
    \For{$j \leftarrow 1$ \KwTo $K$}{
        \textsc{Execute}$(A_t^{\star}[j])$\;
        $o_t \leftarrow \textsc{Observe}()$\;
        $\mathcal{A} \leftarrow \mathcal{A} \cup [A_t^{\star}[j]]$\;
    }

    $z_{\mathrm{prev}} \leftarrow z$\;
}
\Return $\mathcal{A}$\;
\end{algorithm}

\subsection{Latent-space Gradient Planning}
After training, the Transformer-CVAE decoder defines a differentiable reparameterization of  the learned feasible action distribution.At each
planning window, the frozen condition encoder processes the current
observation $o_t$ once to produce fixed visual and proprioceptive tokens. Conditioned on these observation tokens, the frozen decoder $f_{\theta}$ maps a latent code $z \in \mathbb{R}^{k}$ to a $T$-step action sequence:

\begin{equation}
    \hat{A}_t = f_{\theta}(z; o_t) \in \mathbb{R}^{T\times d},
    \label{eq:latent_decode}
\end{equation}

where $\theta$ is fixed at inference. As shown in Algorithm \ref{alg:latent_oc}, we perform planning directly in the latent space by treating $z$ as the decision variable. During planning, only $z$ is updated. The condition tokens and all
network parameters remain fixed, while gradients are propagated through
the decoder to compute updates for $z$.

\paragraph{Extra Task objective}
Given a differentiable task objective $J_{\mathrm{task}}(\cdot)$ defined on the decoded horizon, we solve
\begin{equation}
    z^{\star} = \arg\min_{z \in \mathbb{R}^{k}}
    \; J_{\mathrm{task}}\!\left(f_{\theta}(z; o_t)\right)
    + \lambda_{z}\, J_{\mathrm{prior}}(z),
    \label{eq:latent_opt}
\end{equation}
and set $A_t^{\star}=f_{\theta}(z^{\star}; o_t)$. Since $f_{\theta}$ is differentiable, gradients of the objective backpropagate through the decoder, enabling gradient-based latent updates. In practice, we can apply an existing optimizer such as Adam. Importantly, only $z$ is optimized during planning, while the network parameters remain frozen.

\paragraph{Latent prior regularization}
Optimizing $z$ solely for task performance can push it into regions rarely visited during training, where the decoder may extrapolate and produce trajectories that violate implicit feasibility patterns. To keep optimization within the region of validity of the learned model, we regularize $z$ to remain close to the typical latent distribution induced by demonstrations.

Concretely, we fit a diagonal Gaussian to the latent posterior statistics produced by the encoder over the training dataset, yielding mean $\bar{\mu}\in\mathbb{R}^{k}$ and standard deviation $\bar{\sigma}\in\mathbb{R}^{k}$. We then define a diagonal Mahalanobis penalty\cite{hamasuna2011mahalanobis}
\begin{equation}
    J_{\mathrm{prior}}(z)
    \triangleq
    D_M(z; \bar{\mu}, \bar{\sigma})
    =
    \frac{1}{k}\sum_{i=1}^{k}\frac{(z_i-\bar{\mu}_i)^2}{\bar{\sigma}_i^2}.
    \label{eq:mahalanobis}
\end{equation}
This term penalizes deviations along dimensions where the training distribution has low variance more strongly, discouraging the planner from exploiting brittle latent directions. When $\bar{\mu}=0$ and $\bar{\sigma}=\mathbf{1}$, this reduces to isotropic $L_2$ regularization.

\paragraph{Receding-horizon planning with warm-start}
To handle external environmental disturbances, we execute the planner in a receding-horizon manner. At each planning window, we optimize $z$ using the latest observation $o_t$, decode a horizon $A_t^{\star}$, execute only the first $K$ actions with $K \le T$, and then replan from the updated observation. This design retains multi-step lookahead while remaining reactive through frequent replanning. We additionally warm-start each optimization by initializing $z$ with the optimized latent from the previous planning window since consecutive horizons overlap in time.

\section{EXPERIMENTS}

\subsection{Research Questions and Evaluation Rationale}
As described in Section~III, instead of hand-coding feasibility constraints for contact, collisions, and phase-dependent interaction, we learn a feasibility reparameterization from expert demonstrations and perform gradient-based planning in a low-dimensional latent space conditioned on visual observations. To verify our method's efficiency and performance, we structure the experiments around the following research questions.

\textbf{RQ1: Feasibility learned by the reparameterization.}
When sampling $z$ from the prior, do decoded actions $\hat{A}_t=f_{\theta}(z;o_t)$ remain feasible under phase-dependent constraints?

\textbf{RQ2: Objective-driven performance.}
Does our latent-space optimization planning reduce task cost and work for user-defined objectives?

\textbf{RQ3: Online efficiency of latent optimization.}
For comparable task success and objective performance, does optimizing in the latent space yield accepted planning latency?

\subsection{Experimental Setup}

\begin{figure}
    \centering
    \includegraphics[width=\linewidth]{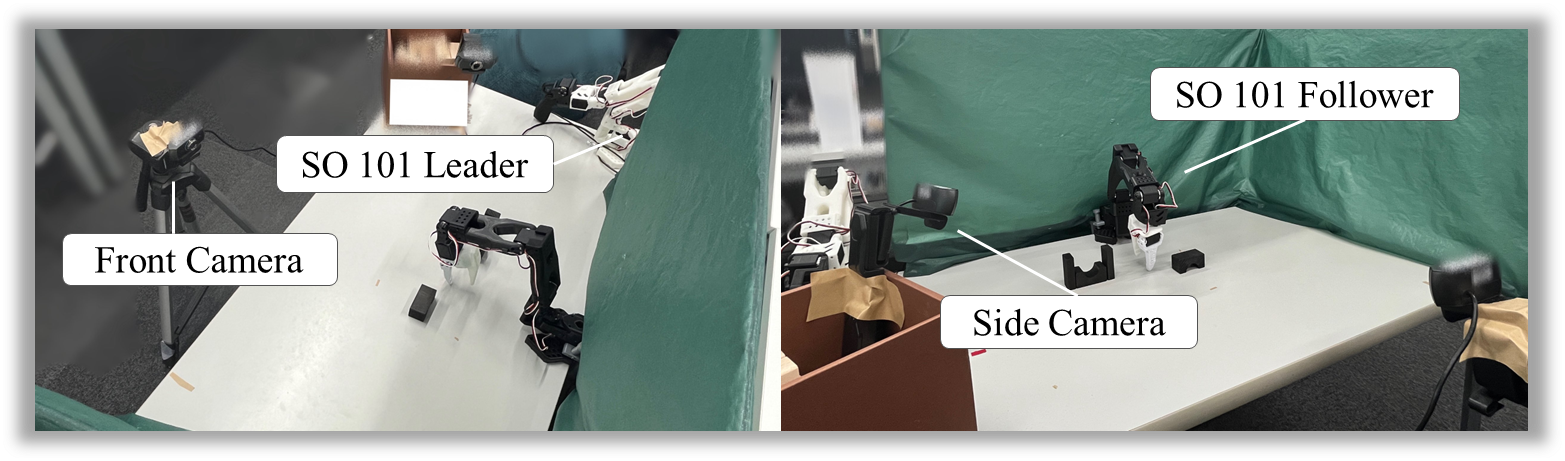}
    \caption{Robot $\&$ Hardware Setup}
    \label{fig:envset}
\end{figure}

\paragraph{Robot Setup}
We conduct our experiments using a single 3D-printed \textbf{LeRobot SO101} 6-DOF robotic arm\cite{cadenelerobot} equipped with a two-finger gripper. As shown in Fig \ref{fig:envset}, the vision system includes two Angetube 920 1080P Stream Webcams: one positioned directly in front of the robotic arm, and the other positioned to the side and front, to supplement depth visibility and reduce occlusion. The capture resolution was set to $640 \times 480$ pixels.

\begin{figure*}
    \centering
    \includegraphics[width=\linewidth]{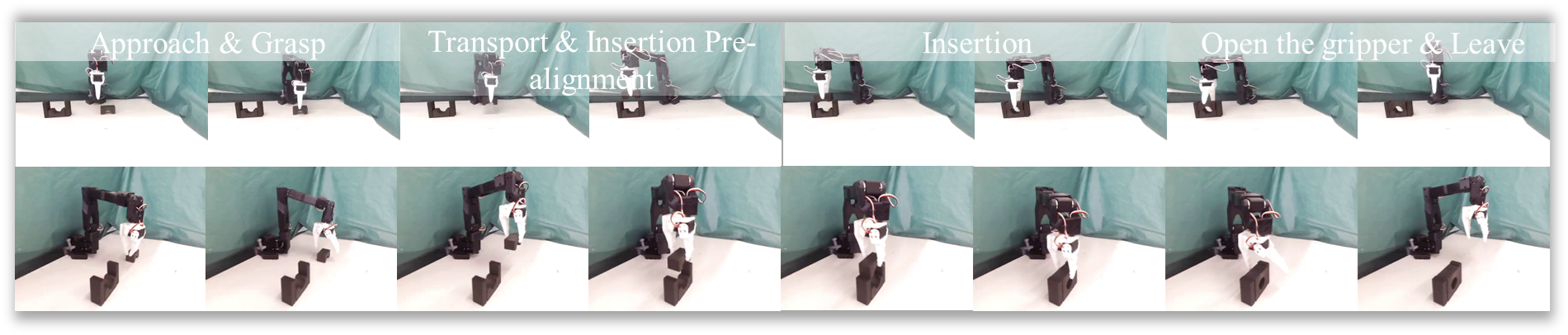}
    \caption{Task Setup Example}
    \label{fig:task_example}
\end{figure*}

\paragraph{Task Setup}
As shown in Fig.~\ref{fig:task_example}, we evaluate our method on a contact-rich block stacking example task with rich constraints. The scene contains an arch-shaped block $A$ to be manipulated, an inverted arch-shaped block $B$ already placed, and two upright square blocks on the both sides that must not be disturbed. The goal is to place $A$ such that the semicircular arcs of $A$ and $B$ align to form a circle, while keeping the side blocks stable.

The task is decomposed into four phases, each associated with distinct constraints.
\begin{itemize}
    \item \textbf{Approach and Grasp.} The gripper moves above and grasps the block $A$.
    Constraints include maintaining a vertically downward end-effector orientation, avoiding collisions with the table and surrounding blocks, and keeping sufficient clearance while approaching.
    \item \textbf{Transport and insertion pre-alignment.} The robot transports $A$ toward the partially built structure and aligns $A$ relative to block $B$.
    Constraints include maintaining a vertically downward gripper orientation, keeping $A$ parallel to $B$, and avoiding contact with the side blocks.
    \item \textbf{Insertion.} The robot inserts $A$ and releases.
    Constraints include predominantly vertical motion of the end-effector and limited insertion speed to reduce impact and disturbance. In our setup, object disturbance should remain within approximately $2\,\mathrm{mm}$ during alignment and insertion to avoid destabilizing the side blocks.
    \item  \textbf{Open the gripper and leave.}
    The robot opens the gripper and returns to one pose.
    Constraint includes the gripper pose not contacting the placed block or the surrounding structure while leaving.
\end{itemize}

\paragraph{Model and Training}
 In our article, the specific structure of Transformer-CVAE was adapted from ACT \cite{zhao2023act}. All processing is trained and inferenced for $5,000$ gradient steps on a single NVIDIA RTX 3090 GPU using the AdamW optimizer with a learning rate of $1 \times 10^{-5}$ and a batch size of 16.

\paragraph{Data Collection}
Each episode took approximately 10–15 seconds for a human operator to complete, which corresponds to about 200-400 time steps at a 30 Hz control rate. We collected 84 feasible demonstrations. Consequently, the total demonstration duration for the example task is roughly 22 minutes; however, accounting for environment resets and occasional teleoperation failures, the actual wall-clock time was approximately 120 minutes.

\subsection{Experiment Results}
\subsubsection{Decoder feasibility under fixed context and latent variation}
We randomly select 40 different latent variables for 25 different object position. For each reset, we keep the fixed initial observation and independently sample latent vectors $z \sim \mathcal{N}(0, I)$. The decoded action is marked feasible if it satisfies all constraints and achieves the task in different phases.

\begin{table}[t]
    \centering
    \caption{Decoder feasibility results}
    \label{tab:decoder_feasibility_fixedctx_latent}
    \vspace{0.5em}
    \begin{tabular}{lccccc}
        \hline
        \textbf{Metric}
        & \textbf{Approach}
        & \textbf{Grasp}
        & \textbf{Transport}
        & \textbf{Insertion}\\
        \hline
        Feasibility rate (\%)
        & $99.3$
        & $99.3$
        & $97.6$
        & $97.0$\\
        \hline
    \end{tabular}
\end{table}

As shown in Table \ref{tab:decoder_feasibility_fixedctx_latent}, the decoder produces actions that satisfy the phase-aligned constraints with high probability across all phases, indicating that feasibility is largely preserved under latent variation. The \textit{Approach} and \textit{Grasp} phases achieve constraints feasibility $99.3\%$. In contrast, feasibility drops slightly in the later phases, with \textit{Transport} at $97.6\%$ and \textit{Insertion} at $97.0\%$. Its trend can be caused by that the later phases are more sensitive. During \textit{Transport}, the carried block must remain parallel to $B$, so even mild lateral drift can cause a collision and affect the next step. During \textit{Insertion}, the motion is further constrained to be vertical and executed at low speed, hard to correct misalignment once the end-effector enters the narrow insertion region. Nevertheless, feasibility remains high overall ($\geq 97\%$), suggesting that the decoder largely preserves phase-consistent constraint satisfaction despite latent variation.

Furthermore, it is observed if the initial localization fails and the robot cannot successfully grasp the object, the robot will re-localize based on visual feedback, rather than following a fixed behavioral pattern, which demonstrates the influence of observation tokens on action planning and shows that our method can adapt to different environmental settings to some extent.

\subsubsection{Latent-Space Optimization Effects}
We define  cost terms that minimize the smoothness-oriented objective. The composite cost function
isdefinedasfollows:
\begin{equation}
    z^\star = \arg\min_{z}\; J(z) = w_{\text{vel}} J_{\text{vel}} + w_{\text{acc}} J_{\text{acc}} + w_{\text{jerk}} J_{\text{jerk}},
\label{eq:cost}
\end{equation}
where $J_{\text{vel}}$, $J_{\text{acc}}$ and $J_{\text{jerk}}$ are the means of the squared first-, second-, and third-order finite differences of the predicted joint angles, averaged over joints and time steps. We fix $w_{\text{vel}}:w_{\text{acc}}:w_{\text{jerk}} = 2:3:5$.

Since the \textit{Insertion} phase is the most sensitive stage of the task, where abrupt changes in acceleration and jerk are most likely to induce impact forces and vibrations to disturb the partially built structure. To directly quantify this risk, we report the mean of the absolute joint accelerations and jerks over the insertion time window from the real observation with $30 \textit{Hz}$, in 30 different environments.

\begin{table}[t]
    \centering
    \footnotesize
    \setlength{\tabcolsep}{2.5pt}
    \renewcommand{\arraystretch}{0.92}
    \caption{The mean of absolute joint jerk ($\overline{|\dddot q|}$), acceleration ($\overline{|\ddot q|}$), and velocity ($\overline{|\dot q|}$) for each joint DoF in the Insertion phase. Lower is better ($\downarrow$).}
    \label{tab:latent_opt_dq_ddq_dddq}
    \vspace{-0.3em}
    \begin{tabular}{llccc}
        \toprule
        \textbf{Var} & \textbf{DoF}
        & $\overline{|\dddot q|}\;(\downarrow)$
        & $\overline{|\ddot q|}\;(\downarrow)$
        & $\overline{|\dot q|}\;(\downarrow)$ \\
        \midrule
        \multirow{7}{*}{$z_{rand}$}
            & 0 & $767.54 \pm 460.75$ & $14.65 \pm 8.83$ & $0.40 \pm 0.27$ \\
            & 1 & $383.82 \pm 317.80$ & $6.83 \pm 5.95$  & $0.15 \pm 0.17$ \\
            & 2 & $8281.70 \pm 1345.67$ & $149.19 \pm 26.16$ & $6.94 \pm 1.68$ \\
            & 3 & $4600.03 \pm 669.95$ & $85.44 \pm 10.97$ & $6.05 \pm 1.52$ \\
            & 4 & $346.14 \pm 142.97$ & $6.84 \pm 2.63$ & $0.21 \pm 0.09$ \\
            & 5 & $0.00 \pm 0.00$ & $0.00 \pm 0.00$ & $0.00 \pm 0.00$ \\
            & Avg & $2396.54 \pm 489.52$ & $43.82 \pm 9.09$ & $2.29 \pm 0.62$ \\
        \midrule
        \multirow{7}{*}{$z^\star$}
            & 0 & $524.64 \pm 477.61$ & $9.56 \pm 8.76$ & $0.29 \pm 0.22$ \\
            & 1 & $150.16 \pm 282.83$ & $3.34 \pm 6.29$ & $0.06 \pm 0.10$ \\
            & 2 & $7113.10 \pm 1363.79$ & $135.50 \pm 27.10$ & $8.62 \pm 1.18$ \\
            & 3 & $4454.42 \pm 952.95$ & $85.18 \pm 16.50$ & $8.06 \pm 1.26$ \\
            & 4 & $\mathbf{36.63} \pm 103.60$ & $\mathbf{0.81} \pm 2.30$ & $\mathbf{0.02} \pm 0.06$ \\
            & 5 & $0.00 \pm 0.00$ & $0.00 \pm 0.00$ & $0.00 \pm 0.00$ \\
            & Avg & $\mathbf{2046.49} \pm 530.13$ & $\mathbf{39.07} \pm 10.16$ & $2.84 \pm 0.47$ \\
        \bottomrule
    \end{tabular}
\end{table}

\begin{figure}
    \centering
    \includegraphics[width=1\linewidth]{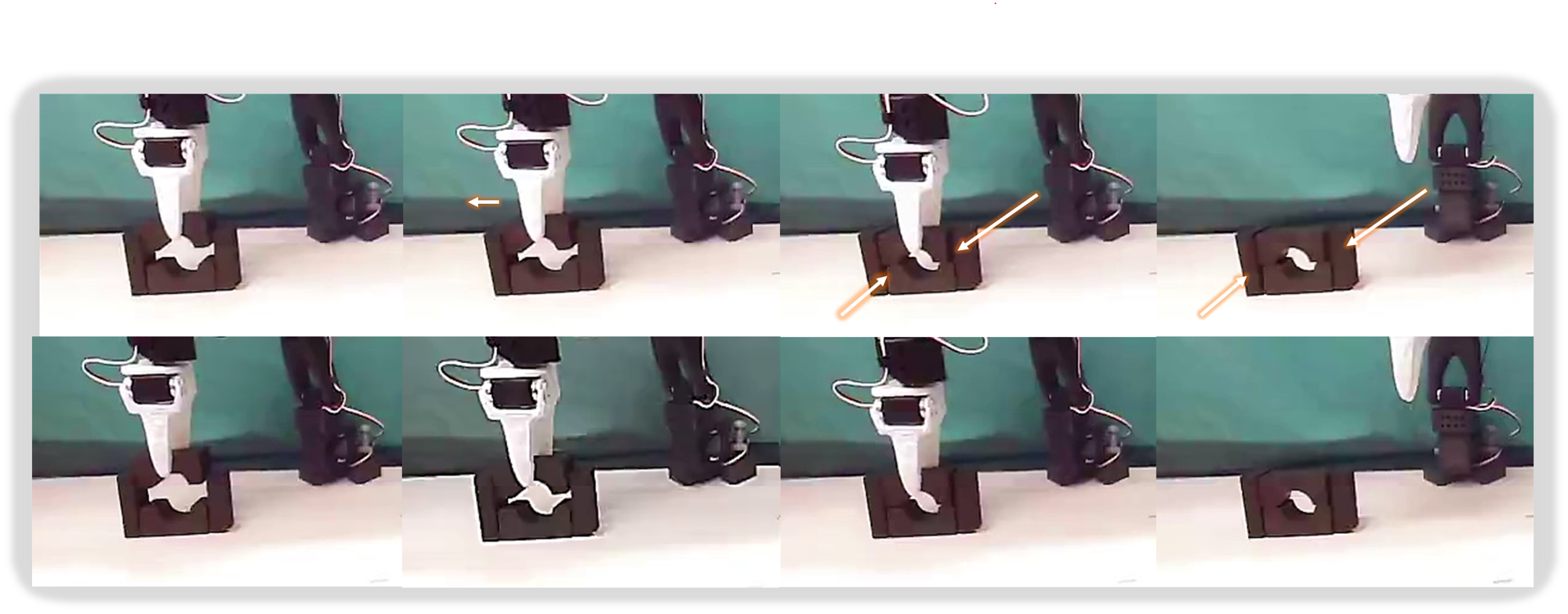}
    \caption{Inserting under different latent choices. Each row shows a time-lapse of a single rollout. Top: $z$ is randomly sampled, which may induce a horizontal bias in the executed motion. As a result, the task may still be successful, but the resulting circle formed by the blocks can exhibit a noticeable lateral offset. Bottom: $z$ is optimized, producing a more stable motion and a final block configuration with reduced horizontal displacement.}
    \label{fig:placeholder}
\end{figure}

\begin{figure}[t]
    \centering
    \begin{subfigure}[t]{0.31\linewidth}
        \centering
        \includegraphics[width=\linewidth]{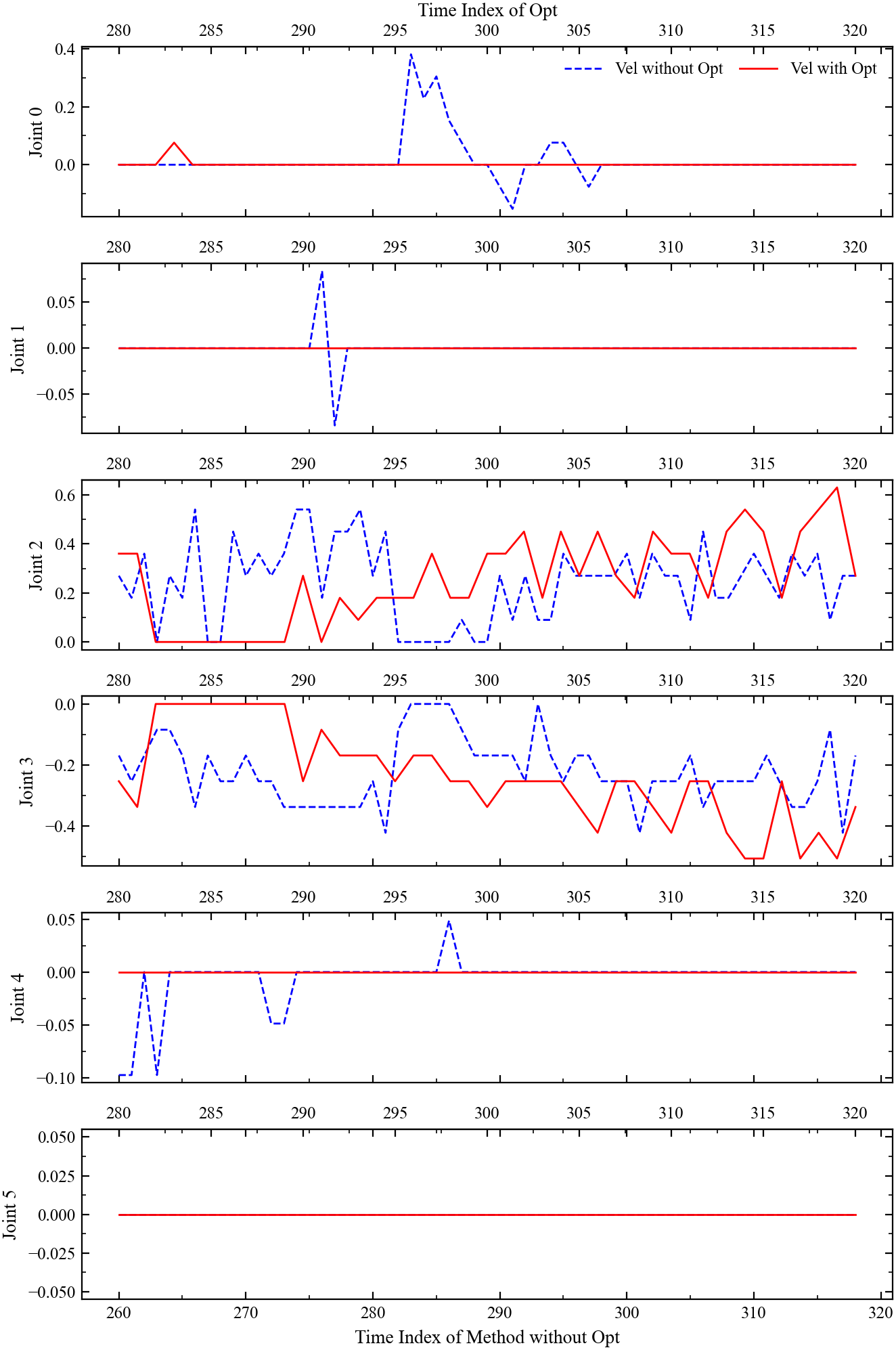}
        \caption{Per-DoF velocity: w/o optimization (blue) vs. optimized (red).}
        \label{fig:compare_dq}
    \end{subfigure}\hfill
    \begin{subfigure}[t]{0.31\linewidth}
        \centering
        \includegraphics[width=\linewidth]{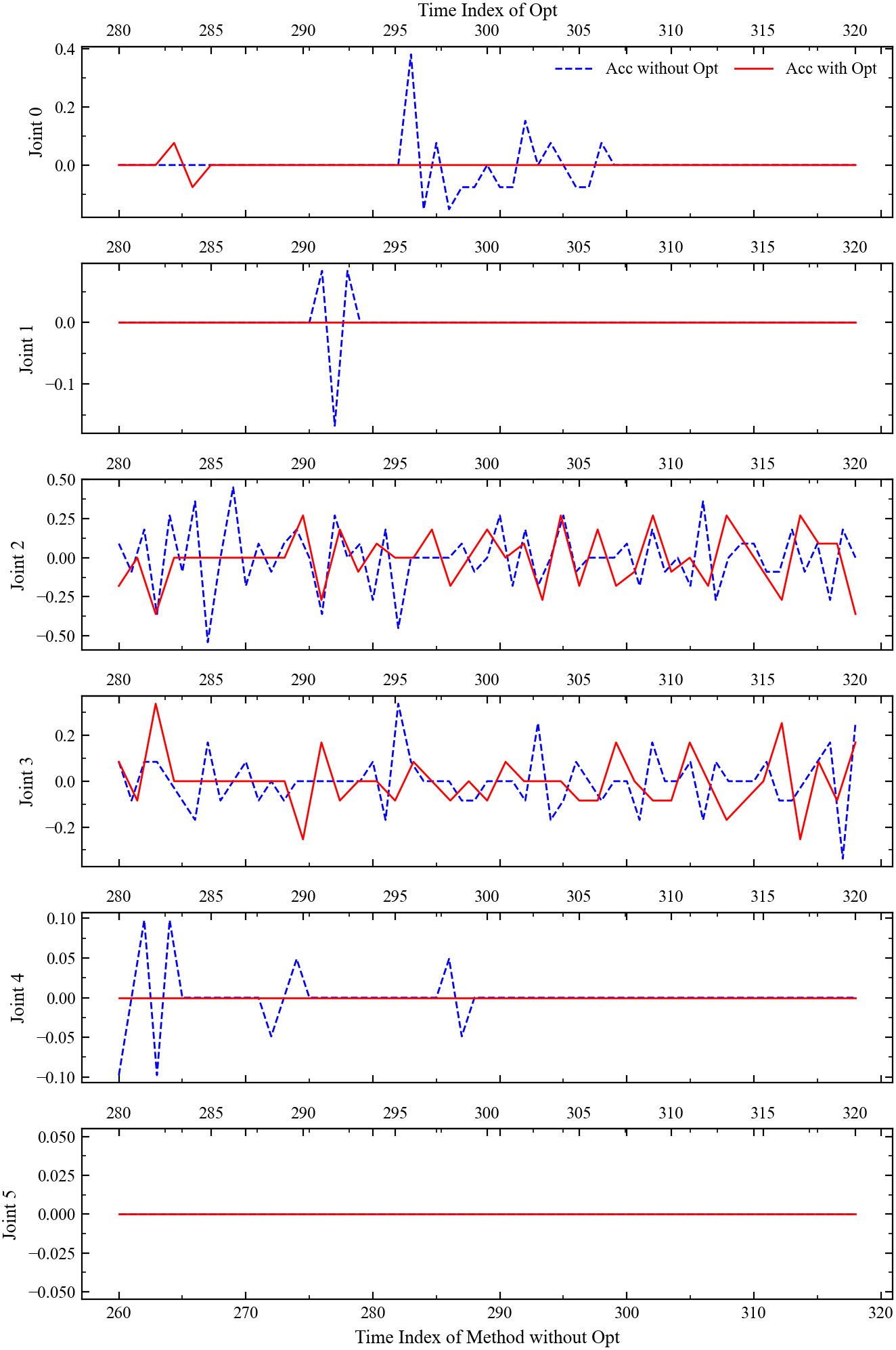}
        \caption{Per-DoF acceleration: w/o optimization (blue) vs. optimized (red).}
        \label{fig:compare_ddq}
    \end{subfigure}\hfill
    \begin{subfigure}[t]{0.31\linewidth}
        \centering
        \includegraphics[width=\linewidth]{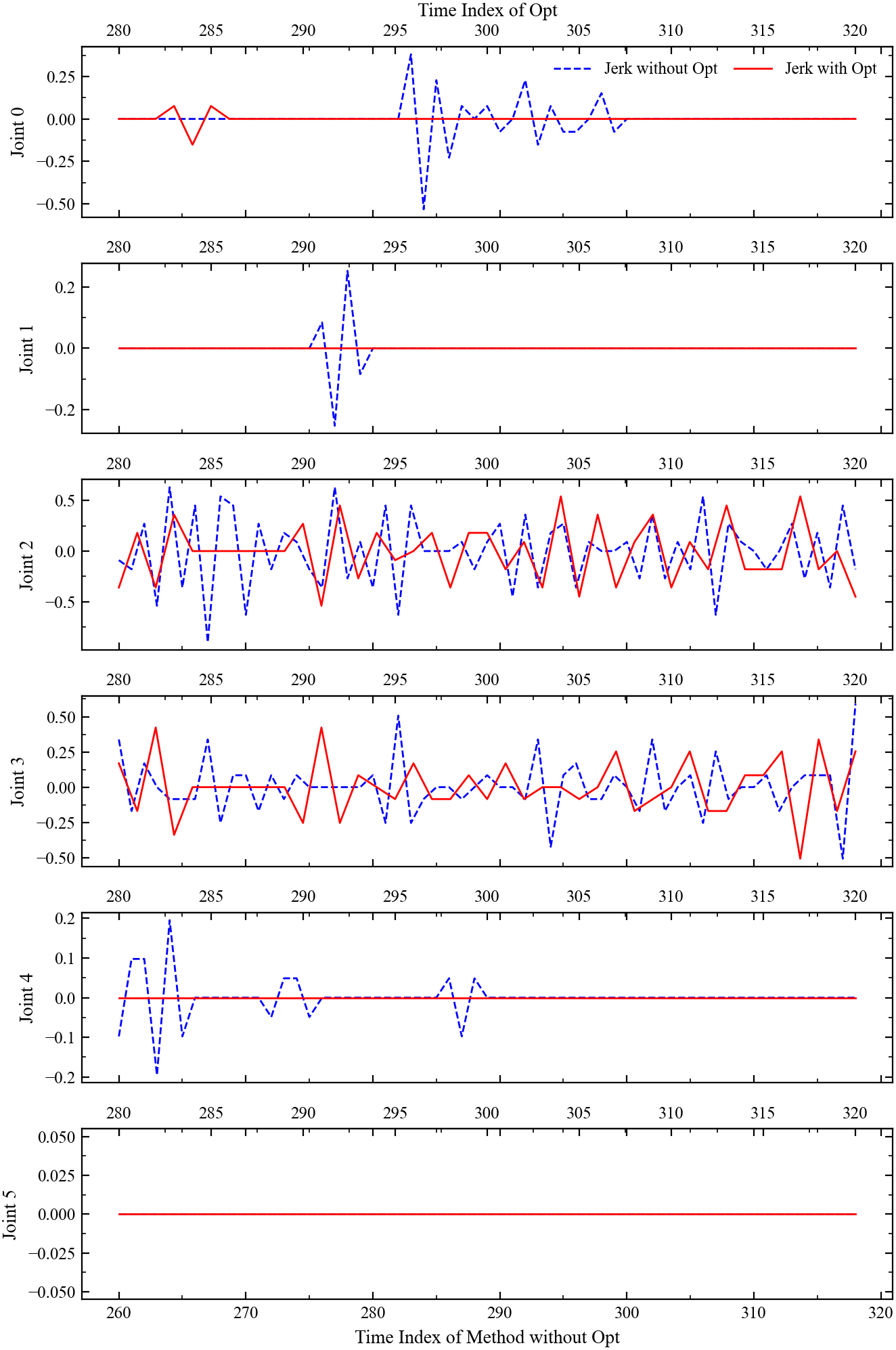}
        \caption{Per-DoF jerk: w/o optimization (blue) vs. optimized (red).}
        \label{fig:compare_jerk}
    \end{subfigure}
    \caption{Per-DoF comparison of velocity, acceleration, and jerk with (red) and without (blue) optimization over the insertion. Only inter-frame differences to demonstrate the trend, without the physical time derivative.}
    \label{fig:compare_ddq_jerk}
\end{figure}

As shown in Table~\ref{tab:latent_opt_dq_ddq_dddq}, latent optimization reduces the average mean absolute jerk about $14.61\%$ and the average mean absolute acceleration about $10.84\%$. It is consistent with Eq.~\ref{eq:cost}, where higher-order smoothness, especially jerk, is emphasized.
 The strongest improvement appears in DoF~4, while DoF~0 and DoF~1 also improve across jerk, acceleration, and velocity. Fig.~\ref{fig:compare_ddq_jerk} further shows that the optimized trajectories suppress spikes and oscillations during insertion, producing smoother motion traces. Figure~\ref{fig:placeholder} illustrates more obviously how the choice of latent variable $z$ affects execution in the maneuver task. When $z$ is sampled randomly, actions can remain task-successful.

However, the mean absolute velocity increases from $2.29$ to $2.84$ with $24.02 \%$, which is primarily driven by DoF~2 and DoF~3. Despite the higher average speed, both DoF~2 and DoF~3 still achieve reductions in the jerk. It could suggest that the optimizer may accept higher velocity in some joints to more effectively suppress acceleration or jerk while maintaining feasibility and achieving the required insertion motion. Additionally, it is expected because $z$ parameterizes an implicit mapping from latent space to the full multi-DoF horizon. Consequently, optimizing $z$ cannot guarantee monotonic improvement for every joint independently and uniformly. Instead, the optimizer may reduce the composite objective in Eq.~\ref{eq:cost} by redistributing smoothness cost across joints, such as allowing slightly higher velocities in some DoFs while substantially suppressing jerk spikes in others, so long as the overall trajectory remains feasible and achieves the required insertion pose.

\subsubsection{Feasibility of Latent-Space Optimization}

We test whether latent-space optimization produces successful objective-driven updates by varying the jerk weight $w_{\text{jerk}}$ while keeping all other loss weights fixed as $0.1$.
For each optimization iteration in each action sequence plan, we compute a scalar jerk cost $J_{\text{jerk}}$ from the decoded joint trajectory and record whether this cost decreases relative to the previous iteration. We treat an update as successful and objective-driven if it produces a descent step on the jerk term, i.e., $J_{\text{jerk}}$ is lower than in the previous iteration.
We then report the descent success ratio of Jerk term $J_{\text{jerk}}$, defined as the fraction of all valid iteration-to-iteration updates across all plans for which the $J_{jerk}$ decreases. The metric measures the effectiveness of latent optimization in consistently reducing the targeted jerk term during iterative refinement.

\begin{figure}[t]
    \centering
    \begin{minipage}[t]{0.46\linewidth}
        \centering
        \includegraphics[width=\linewidth]{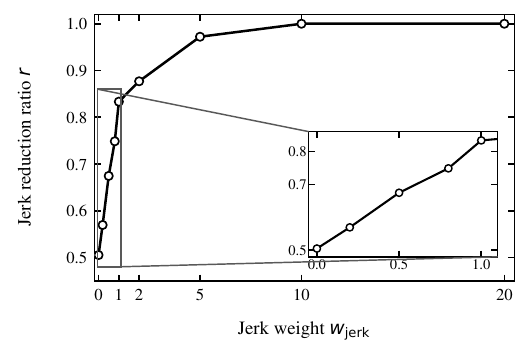}
        \caption{Jerk Descent Success Ratio under Different Weights}
        \label{fig:Sensitivity_jerk}
    \end{minipage}\hfill
    \begin{minipage}[t]{0.46\linewidth}
        \centering
        \includegraphics[width=\linewidth]{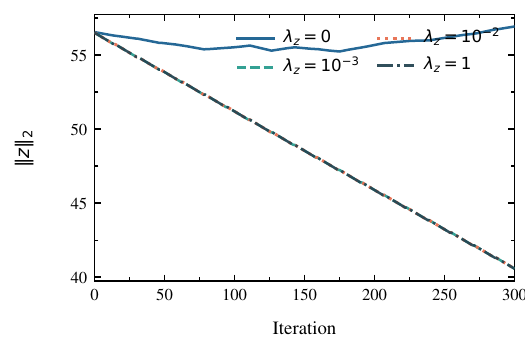}
        \caption{$z$ Norm Across Optimization Iterations for Different Prior Weights}
        \label{fig:penalty}
    \end{minipage}
\end{figure}

As shown in Fig. \ref{fig:Sensitivity_jerk}, increasing $w_{\text{jerk}}$ monotonically increases jerk reduction ratio in the updating process, with a clear saturation effect. When $w_{\text{jerk}}=0$, the successful descent rate is $\approx 0.5$, indicating that the $J_{jerk}$ is almost randomly updating. There is no systematic improvement and driven by jerk cost term as expected. However, increasing $w_{\text{jerk}}$ makes nearly every update a descent step on $J_{\text{jerk}}$. It demonstrates that the latent variable update is not arbitrary, but instead follows the user-specified objective. Additionally, the saturation further suggests that once the jerk term dominates the optimization direction, increasing its weight beyond a certain level yields diminishing returns in terms of descent consistency. In summary, it verifies that the proposed latent-space optimization framework can produce objective-driven updates, and that the optimization behavior remains controllable through the choice of loss weighting.

\subsubsection{Ablation Study of Penalty Terms}

To evaluate the prior penalty, we initialize $z$ to $10$ which is far from the latent mean and vary the weight $\lambda_z$ in Eq.\ref{eq:latent_opt}. With $\lambda_z$ is $0$, latent variable $z$ cannot decrease and the planner
remains in low-probability regions; in real execution, it
causes failure during \textit{Approach-and-Grasp}, where the arm jitters above block \textit{A} and never secures a grasp. For any non-zero penalty, $z$ is pulled back toward the mean so that after 1-2 attempts of grasp action chunk, the full task succeeds despite minor trajectory jitter. This ablation confirms that the prior penalty is crucial for feasibility-preserving latent optimization by steering the search away from low-probability latent regions that are unlikely to satisfy the implicit constraints, especially under poor initialization.

We further observe switching from $\lambda_z=0$ to a small non-zero value, such as $10^{-3}$ produces a qualitative change in the optimization dynamics. In contrast, increasing the weight further from $10^{-3}$ to $1$ yields only marginal differences in both the $\|z\|_2$ updating and the qualitative task outcome. It suggests that the dominant effect can come from \emph{activating} the prior-aware objective term, and that once the penalty term is present, the overall dynamics may become relatively insensitive to its exact scale. A possible explanation is that the relative scaling between the task objective and the prior term can be partially compensated by Adam-style adaptive step normalization. In conclusion, a small non-zero $\lambda_z$ is sufficient to obtain the feasibility-preserving effect in practice.

\subsubsection{Efficiency Analysis}
We optimize a 32-dimensional latent variable $z \in \mathbb{R}^{32}$, which is substantially smaller than directly optimizing a full action chunk in the original action space.
In our setup, each action is 6-DoF and the chunk length is 60, yielding $6 \times 60 = 360$ optimization variables in the original space. The reparameterized decoder contains approximately $37.695$M parameters, and one optimization iteration, including forward decoding plus backpropagation through the frozen decoder to update $z$, takes about $0.0196\,\mathrm{s}$ on an RTX 3090. After the first iteration, it takes about $0.0160\,\mathrm{s}$, which is less than the first iteration. It suggests, to some extent, that our warm-start strategy can reduce the computational cost of optimization.

Despite the reduced optimization dimension, latency can still arise due to iterative refinement. In practice, we optimize smoothness objectives at least 15 iterations, resulting in an online planning time of roughly $\gtrsim 0.24\,\mathrm{s}$.
Its delay introduces a non-negligible pause in the online optimization, which is undesirable for reactive manipulation. It could be solved by buffer assignment or by a temporal ensemble policy with action chunk \cite{zhao2023act, black2025realtime}.

\section{CONCLUSIONS}
Robotic manipulation can be posed as constrained optimization, but in contact-rich tasks, the key feasibility constraints are implicit, hybrid, and task-dependent, making them hard to model and maintain manually. To address this, we learn a data-driven reparameterization of the feasible action space from demonstrations, enabling efficiency unconstrained optimization planning. Additionally, our method does not require explicit geometric models or object CAD representations. Instead, it relies solely on RGB visual feedback and current robot state, allowing the robot to interact with objects in real time while supporting user-defined objective preferences during optimization. We evaluate the approach on a constraint-rich manipulation task and show that feasibility is largely preserved. Moreover, latent-space refinement improves motion quality, reducing insertion-phase jerk by $14.61\%$ and acceleration by $10.84\%$.
However, iterative latent refinement can still introduce noticeable action delays when many gradient steps are required, despite the reduced decision dimension. Besides, the approach depends on the coverage of the demonstration dataset. In the future, we plan to improve inference architecture such as running asynchronous inference to reduce the delay in online optimization. We also aim to scale to combinatorially growing, task-dependent constraints by integrating active data collection and online adaptation to continually expand feasible-action coverage across objects and tasks.

\addtolength{\textheight}{-12cm}

\section*{ACKNOWLEDGMENT}

This research was supported by JSPS KAKENHI Scientific Research (S) Grant Number 22H05002. And thank We also acknowledge Yanbo Wang and Yongqiang Dou for their insightful discussions and generous support in providing the hardware used in this research.

\bibliographystyle{IEEEtran2etal}
\bibliography{references}
\end{document}